\IfFileExists{main.tex}{
\makeatletter
\def\input@path{{paper/}}
\makeatother
\documentclass[final,onefignum,onetabnum]{siamart251216}
\usepackage[T1]{fontenc}
\usepackage{amsfonts,amssymb,mathtools,microtype}
\usepackage{graphicx,booktabs,array,enumitem,placeins,needspace}
\usepackage{tikz}
\usetikzlibrary{arrows.meta}
\graphicspath{{./}{paper/}}
\newsiamremark{assumption}{Assumption}
\newsiamremark{remark}{Remark}
\numberwithin{equation}{section}
\numberwithin{theorem}{section}
\setlength{\emergencystretch}{1.8em}
\setlength{\parindent}{0.25in}
\setlist[itemize,enumerate]{leftmargin=2em}
\definecolor{red2}{RGB}{204,0,0}
\definecolor{blue2}{RGB}{0,103,165}
\hypersetup{colorlinks,linkcolor=blue2,citecolor=red2,urlcolor=blue2}

\newcommand{\R}{\mathbb R}
\newcommand{\Sph}{\mathbb S}
\newcommand{\Mu}{\mathcal M_u}

\newcommand{\N}{\mathcal N}

\title{Mitigating Rank Collapse in Self-Attention Dynamics with Recurrent Memory}
\author{Zhiwei Gao\thanks{Division of Applied Mathematics, Brown University,
Providence, RI 02912, USA
(\mbox{\email{zhiwei\_gao@brown.edu}}, \mbox{\email{yuan\_chen1@brown.edu}},
\mbox{\email{george\_karniadakis@brown.edu}}).}
\and Yuan Chen\footnotemark[1]
\and George Em Karniadakis\footnotemark[1]}
\headers{Mitigating Rank Collapse in Self-Attention Dynamics}{Z. Gao, Y. Chen, and G. E. Karniadakis}
\hypersetup{pdftitle={Mitigating Rank Collapse in Self-Attention Dynamics with Recurrent Memory},pdfauthor={Zhiwei Gao, Yuan Chen, George Em Karniadakis},pdfsubject={Hybrid self-attention, noncollinear attraction}}

\begin{document}
\maketitle
\begin{abstract}
In this paper, we study how recurrent memory affects rank collapse in hybrid self-attention dynamics for transformers. It is known that when each token attends only to itself and preceding tokens, pure softmax attention drives almost every initial configuration toward a common direction. We show that mixing softmax attention with recurrent memory can produce locally attracting families of rank-two equilibria, allowing tokens to retain distinct directions at infinite depth. We consider three memory rules motivated by practical architectures, namely constant matrix memory, state-dependent scalar forgetting, and gated delta rules. For these rules, neither softmax attention nor recurrent memory alone admits a stable noncollinear equilibrium. We derive explicit sufficient conditions on memory anisotropy or state-dependent gating under which mixing gives rise to such equilibria. Numerical experiments illustrate convergence to
rank-two equilibria in the hybrid dynamics. Consistent with
our theoretical findings, a pretrained Mamba-2 hybrid model
exhibits less pronounced rank collapse than a comparably
sized Transformer at finite depth.
\end{abstract}

\section{Introduction}\label{sec:intro}
Large Language Models are widely used for text generation, translation, and question answering, including adaptation to new tasks from prompts \cite{brown2020}. Transformers \cite{vaswani2017} are central to these advances through self-attention, with applications extending to image recognition \cite{dosovitskiy2021} and protein structure prediction \cite{jumper2021}. These successes motivate mathematical studies of what Transformers can learn and how token representations evolve across layers.

Mathematical studies of Transformers have addressed approximation \cite{cole2025dynamics,shi2026,yun2020}, generalization \cite{havrilla2024,shen2025noisy,shi2026}, and in-context learning \cite{bai2023,shen2026icl,vonoswald2023}, with applications to operator learning and the prediction of dynamical systems \cite{cole2025linear,cole2025dynamics,li2023icl}. Following the dynamical interpretation of residual networks \cite{e2017}, one can model tokens as interacting particles with depth playing the role of time. This perspective has led to studies of doubly stochastic attention \cite{sander2022}, clustering in softmax attention \cite{geshkovski2023,geshkovski2025}, and spherical mean-field dynamics \cite{burger2025}. Related results concern synchronization on circles and spheres \cite{criscitiello2026,polyanskiy2025}, metastable clusters \cite{geshkovski2024metastability}, and multistability \cite{altafini2025}.

For softmax attention with identity values, when each token attends only to itself and preceding tokens, almost every initial configuration converges to complete alignment with the first token \cite{karagodin2024}. This alignment implies \emph{rank collapse}, i.e., the limiting token matrix has rank one. Extensions to multihead and time-dependent models are given in \cite{rodriguez2025}. Suitable choices of value matrices and normalization can admit higher-rank equilibria \cite{wu2024}. In this work, we investigate how coupling softmax attention with recurrent memory can mitigate rank collapse by sustaining a second independent direction, even with the identity value map.

We consider a simplified model of hybrid self-attention on the unit sphere. Let $X$ denote the token configuration and $x_i$ the token at position $i$. The dynamics take the schematic form
\begin{equation*}
 \dot{x}_i=\mathcal P_{x_i}
 \Big[(1-\alpha)\mathrm{Attention}(X)_i+\alpha M_i^\top x_i\Big],
 \; M_i=\mathrm{Update}(M_{i-1},x_i).
\end{equation*}
Here $\mathcal P_{x_i}$ is the tangent projection. The operator $\mathrm{Attention}$ is softmax attention over the current and preceding tokens \cite{rigollet2026meanfield,vaswani2017}, and $M_i$ is the memory matrix updated at position $i$. The mixing coefficient $\alpha\in[0,1]$ controls the relative contributions of the two mechanisms. Both contributions are linear combinations of $x_1,\ldots,x_i$. The softmax weights are strictly positive, whereas the memory coefficients may have either sign. When the preceding tokens are aligned, the memory term can therefore balance the softmax attraction toward their common direction at a noncollinear equilibrium. Local attraction then depends on how the memory coefficients vary with the direction of $x_i$.

Our main contributions are as follows.
\begin{itemize}[itemsep=4pt,topsep=4pt]
\item \emph{Rank-two equilibria induced by mixing.}
We show that mixing softmax attention with recurrent memory
can produce locally attracting families of rank-two equilibria,
even though neither component alone admits a stable
noncollinear equilibrium for the three memory rules considered.
Nearby trajectories converge exponentially to individual
equilibria and thus avoid rank collapse. These families coexist
with the fully aligned state, which remains locally exponentially
stable for every mixing coefficient.

\item \emph{Memory structure and critical behavior.}
We derive explicit sufficient conditions for the emergence
of these attracting families in terms of memory anisotropy
or state-dependent gating. As the mixing coefficient approaches
the antipodal threshold, both the second singular value of the
equilibrium token matrix and the slowest transverse decay rate
vanish linearly along the constructed branch.

\item \emph{Token geometry in pretrained models.} We compare a pretrained Mamba-2 hybrid and a Transformer on the same 16 passages from WikiText-2. The median second singular values are similar at the embedding layer. At the final block, the hybrid has a larger second singular value on every passage, as shown in Section~\ref{sec:pretrained-rank}.
\end{itemize}

Section~\ref{sec:model} introduces the model. Section~\ref{sec:geometry} analyzes the equilibrium structure, constructs noncollinear equilibria, and gives explicit conditions for three memory rules. Section~\ref{sec:attraction} establishes local convergence and analyzes the antipodal transition. Numerical experiments and conclusions appear in Sections~\ref{sec:numerics} and~\ref{sec:conclusion}.

\section{Model Setup}\label{sec:model}
A Transformer processes a token sequence by repeatedly updating its vector representations across layers. We consider a fixed sequence of $n\ge2$ tokens, each represented by a vector in $\R^d$, with $d\ge2$. For token position $i\in\{1,\ldots,n\}$ and layer index $\ell=0,1,\ldots$, let $x_i^\ell\in\R^d$ be the corresponding column vector, with $\ell=0$ denoting the input layer. We arrange these vectors rowwise in the \emph{token configuration} $X^\ell=[x_1^\ell\;\cdots\;x_n^\ell]^\top\in\R^{n\times d}$. Each layer updates $X^\ell$ to $X^{\ell+1}$, preserving both dimensions. When defining an interaction within one layer, we omit $\ell$ and write $x_i$ and $X$. We use Euclidean norms for vectors, operator norms for matrices, and $\|X\|_\infty=\max_i\|x_i\|$ for token configurations.

\subsection{Preliminaries}\label{sec:preliminaries}
Our model is driven by a weighted combination of softmax attention and recurrent linear attention. We first define these two operators.

\subsubsection{Softmax Attention}\label{sec:softmax-attention}
For fixed query, key, and value matrices $Q,K,V\in\R^{d\times d}$, define $q_i=Qx_i$, $k_i=Kx_i$, and $v_i=Vx_i$. Softmax attention is an operator $\mathcal A:\R^{n\times d}\to\R^{n\times d}$ with $i$th output row $\mathcal A_i(X)^\top$, where \cite{vaswani2017}
\[
 \mathcal A_i(X)=\sum_{j=1}^{i}a_{ij}(X)v_j,
 \quad
 a_{ij}(X)=\frac{e^{\beta q_i^\top k_j}}{\sum_{r=1}^{i}e^{\beta q_i^\top k_r}}.
\]
The output at position $i$ depends only on $x_1,\ldots,x_i$. The inverse temperature $\beta>0$ controls the concentration of the weights. Larger $\beta$ favors larger query--key inner products.

Following \cite{geshkovski2025}, we take $Q=K=V=I$ and restrict the token vectors to the unit sphere $\Sph^{d-1}=\{x\in\R^d:\|x\|=1\}$. The resulting operator $\mathcal A^{\mathrm F}:(\Sph^{d-1})^n\to\R^{n\times d}$ is defined rowwise by
\begin{equation}\label{eq:softmax}
 \mathcal A_i^{\mathrm F}(X)=\sum_{j=1}^{i}a_{ij}(X)x_j,
 \quad
 a_{ij}(X)=\frac{e^{\beta x_i^\top x_j}}{\sum_{r=1}^{i}e^{\beta x_i^\top x_r}}.
\end{equation}

\subsubsection{Recurrent Linear Attention}\label{sec:recurrent-attention}
Motivated by recurrent linear attention and fast-weight programming~\cite{katharopoulos2020,schlag2021}, we consider an unnormalized matrix-memory model with identity query, key, and value maps. Define $\mathcal A^{\mathrm L}:(\Sph^{d-1})^n\to\R^{n\times d}$ rowwise by
\begin{equation}\label{eq:memory}
 \begin{aligned}
 \mathcal A_i^{\mathrm L}(X)&=M_i(X)^\top x_i,\quad i=1,\ldots,n,\\
 M_i(X)&=\mathsf A(x_i)M_{i-1}(X)+b(x_i)x_ix_i^\top,\quad M_0=0.
 \end{aligned}
\end{equation}
Here $\mathsf A:\Sph^{d-1}\to\R^{d\times d}$ and $b:\Sph^{d-1}\to(0,\infty)$ are functions of the current token. The transition matrix $\mathsf A(x_i)$ modifies the previous memory, and the scalar write weight $b(x_i)$ controls the new contribution. The recurrent state $M_i\in\mathbb R^{d\times d}$ has a size independent of the sequence length. At each depth it is recomputed from the current token configuration. For symmetric matrices, we write $B\prec C$ if $C-B$ is positive definite. We consider three memory rules.
\begin{enumerate}[label=\arabic*.,font=\normalfont,itemsep=3pt,topsep=3pt]
\item \emph{Constant matrix memory.} A constant symmetric matrix $\mathsf A(x)=A$, with $0\prec A\prec I$, gives anisotropic fading memory. In an eigenbasis of $A$, the transition matches gated linear attention with fixed gates \cite{yang2024}.
\item \emph{State-dependent scalar forgetting.} $\mathsf A(x)=\gamma(x)I$, with $0<\gamma(x)<1$, gives scalar forgetting. For constant $\gamma$ and $b=1$, $M_i=\gamma M_{i-1}+x_ix_i^\top$, the exponentially weighted form of an additive key--value memory \cite{katharopoulos2020,yang2024}.
\item \emph{Gated delta rule.} $\mathsf A(x)=\rho(x)(I-\delta(x)xx^\top)$ and $b(x)=\delta(x)$ give the gated delta rule with identity keys and values \cite{schlag2021,yang2025},
\[
 M_i=\rho(x_i)M_{i-1}
 +\delta(x_i)x_i\bigl(x_i-\rho(x_i)M_{i-1}^\top x_i\bigr)^\top.
\]
For $0<\rho,\delta<1$, the transition eigenvalues are $\rho(1-\delta)$ along $x$ and $\rho$ orthogonally to $x$.
\end{enumerate}

\subsection{Hybrid Attention Model}\label{sec:hybrid-attention}
For a mixing fraction $\alpha\in[0,1]$, we define $\mathcal A_\alpha^{\mathrm H}:(\Sph^{d-1})^n\to\R^{n\times d}$ rowwise by
\begin{equation}\label{eq:hybrid-attention}
 \mathcal A_{\alpha,i}^{\mathrm H}(X)
 =\alpha\mathcal A_i^{\mathrm L}(X)+(1-\alpha)\mathcal A_i^{\mathrm F}(X).
\end{equation}
The endpoints $\alpha=0$ and $\alpha=1$ give pure softmax and pure recurrent memory, respectively.
\begin{assumption}\label{ass:basic}Throughout the paper we assume the following.
\begin{itemize}[itemsep=2pt,topsep=3pt]
\item For the $\mathcal{A}^{\mathrm F}$ \eqref{eq:softmax}, inverse temperature $\beta>0$ is fixed.
\item For the $\mathcal{A}^{\mathrm L}$ \eqref{eq:memory}, $\mathsf A$ and $b$ are $C^2$, and
\begin{equation}\label{eq:pointwise-spd}
 \mathsf A(x)=\mathsf A(x)^\top,\quad
 0\prec\mathsf A(x)\prec I,\quad b(x)>0.
\end{equation}
\item The same functions $\mathsf A$ and $b$ are used at every position and depth, independently of the mixing fraction.
\end{itemize}
\end{assumption}

Following the dynamical formulation of self-attention \cite{geshkovski2025}, we consider the normalized residual layers
\begin{equation}\label{eq:layer}
 x_i^{\ell+1}
 =\N\bigl(x_i^\ell+h\mathcal A_{\alpha,i}^{\mathrm H}(X^\ell)\bigr),
\end{equation}
where $\N(y)=\frac{y}{\|y\|}$ and $h>0$ is the residual step size. To obtain the continuous-depth model, we expand the normalization for $\|x\|=1$:
\[
 \N(x+hv)
 =x+h(I-xx^\top)v+O(h^2).
\]
Thus, setting $t=\ell h$ and letting $h\to0$, the layer update formally yields
\begin{equation}\label{eq:ode}
 \dot x_i=F_i(X,\alpha):=\mathcal P_{x_i}\mathcal A_{\alpha,i}^{\mathrm H}(X),
 \quad x_i(0)=x_i^0\in\Sph^{d-1},
\end{equation}
where $\mathcal P_x=I-xx^\top$ projects onto $T_x\Sph^{d-1}=\{v\in\R^d:x^\top v=0\}$ and $t$ represents network depth.

We denote the fixed first token by $u:=x_1^0$, so the dynamics evolve on $\Mu=\{X\in(\Sph^{d-1})^n:x_1=u\}$.

\subsubsection{Basic Properties}\label{sec:basic-properties}
For $1\le j<i\le n$, define the ordered product
\[
 \Pi_{ij}(X)=\mathsf A(x_i)\cdots\mathsf A(x_{j+1}),
\]
where the special case is $ \Pi_{ii}=I$. Expanding \eqref{eq:memory} gives
\begin{equation}\label{eq:memory-expansion}
 \begin{aligned}
 M_i&=\sum_{j=1}^{i}\Pi_{ij}(X)b(x_j)x_jx_j^\top,\\
 \mathcal A_i^{\mathrm L}(X)&=\sum_{j=1}^{i}\ell_{ij}(X)x_j,
 \quad \ell_{ij}(X)=b(x_j)x_i^\top\Pi_{ij}(X)x_j.
 \end{aligned}
\end{equation}
The softmax weights $a_{ij}$ are strictly positive, whereas the memory coefficients $\ell_{ij}$ can have either sign. Recurrent memory can therefore counteract the attraction induced by softmax attention, which contributes to the appearance of non-collinear equilibrium. Both self contributions are radial and vanish under $\mathcal P_{x_i}$, so \eqref{eq:ode} becomes
\begin{equation}\label{eq:expanded}
 \dot x_i=F_i(X,\alpha)=\sum_{j=1}^{i-1}
 [\alpha \ell_{ij}(X)+(1-\alpha)a_{ij}(X)]\mathcal P_{x_i}x_j.
\end{equation}
We denote the full vector field by $F(X,\alpha)=[F_1(X,\alpha)\;\cdots\;F_n(X,\alpha)]^\top$, so that $\dot X=F(X,\alpha)$. The self-weight remains in the softmax denominator in \eqref{eq:softmax}.

\begin{proposition}\label{prop:flow}
Under Assumption~\ref{ass:basic}, \eqref{eq:ode} generates a unique complete $C^2$ flow on $\Mu$.
\end{proposition}
\begin{proof}
The $C^2$ vector field $F(\cdot,\alpha)$ in \eqref{eq:expanded} is tangent to the compact manifold $\Mu$, so the conclusion follows from standard ODE theory \cite{teschl2012}.
\end{proof}

\section{Equilibrium Structure}\label{sec:geometry}
We compare the ranks of stable equilibria under pure softmax attention, pure recurrent memory, and their mixture. The key question is whether a stable rank-two equilibrium family can coexist with stable complete alignment.

Throughout Sections~\ref{sec:geometry} and~\ref{sec:attraction}, Assumption~\ref{ass:basic} holds, $n,d$ are finite, and $x_1=u$ is fixed. We write $U=(u,\ldots,u)$ for complete alignment and $\overline X=(\overline x_1,\ldots,\overline x_n)$ for an equilibrium. Let $J_{ij}(X,\alpha)$ denote the tangent Jacobian blocks on $\Mu$ of the vector field $F(\cdot,\alpha)$ in \eqref{eq:expanded}. Since $F_i$ depends only on $x_1,\ldots,x_i$, we have $J_{ij}=0$ for $j>i$. Thus $J$ is block lower triangular, and its spectrum is the union of the spectra of its diagonal blocks.

\subsection{Aligned Equilibria}\label{sec:aligned-equilibria}
The fully aligned equilibrium $U$ is locally exponentially stable uniformly in the mixing coefficient $\alpha\in[0,1]$. At $U$, every projected interaction in \eqref{eq:expanded} vanishes. For $2\le k\le n$, we call $(x_1,\ldots,x_{k-1})$ an \emph{aligned prefix} when $x_1=\cdots=x_{k-1}=u$. The linearization at $U$, computed in Appendix~\ref{app:baseline}, gives the following stability estimate.

\begin{proposition}\label{prop:aligned}
For every $\alpha\in[0,1]$, the equilibrium $U$ is locally exponentially stable on $\Mu$. More precisely, there are $r,C,\eta>0$, independent of $\alpha$, such that
\begin{equation}\label{eq:aligned-decay}
 \|X(t)-U\|_\infty\le Ce^{-\eta t}\|X(0)-U\|_\infty,
 \quad t\ge0,
\end{equation}
whenever $\|X(0)-U\|_\infty<r$.
\end{proposition}

\subsection{Pure Softmax Attention}\label{sec:pure-softmax}
At $\alpha=0$, the hybrid dynamics reduce to the pure softmax dynamics,
\begin{equation}
    \dot{x}_i=\sum_{j<i}a_{ij}(X)\mathcal{P}_{x_i}x_j,
\end{equation}
where $a_{ij}(X)\geq e^{-2\beta}/i>0$. By~\cite{karagodin2024}, Fubini's theorem, and rotational equivariance
of (3.2), for almost every initial configuration in
$\mathcal M_u$,
\begin{equation}
    \lim_{t\to\infty}x_i(t)=u,\quad i=1,\ldots,n.
\end{equation}
Thus, almost every initial configuration undergoes rank-one collapse. Moreover, every equilibrium other than $U$ is unstable.
Indeed, at the first position $k$ with $x_k\neq u$,
the equilibrium condition forces $x_k=-u$, yielding
$J_{kk}=a(-u)I_{d-1}\succ0$.

\subsection{Pure Memory Attention}\label{sec:pure-memory}
At $\alpha=1$, we consider the three rules introduced in Section~\ref{sec:recurrent-attention}, with $b(x)=1$ for constant matrix memory and state-dependent scalar forgetting, and constant $\rho$ for the gated delta rule. For each rule, the first noncollinear token at equilibrium contributes a positive eigenvalue to the linearization, as shown in Appendix~\ref{app:baseline}.

\begin{proposition}\label{prop:pure-memory}
In the pure memory regime, i.e., when $\alpha=1$, none of the three memory rules above admits a stable noncollinear equilibrium on $\Mu$.
\end{proposition}

It follows from Section~\ref{sec:pure-softmax} and Proposition~\ref{prop:pure-memory} that, for the three rules considered here, every stable equilibrium of either pure model has rank one.

\subsection{Construction of Noncollinear Equilibria}
\label{sec:noncollinear-equilibria}
For $0<\alpha<1$, the two mechanisms can balance at a noncollinear configuration. We exploit this balance to construct rank-two equilibria.

\subsubsection{Scalar Reduction of System~\texorpdfstring{\eqref{eq:ode}}{(\getrefnumber{eq:ode})}}
With the preceding tokens fixed at $u$, the equilibrium condition at position $k$ reduces to a scalar equation. Solving the remaining token equations then completes the configuration. Appendix~\ref{app:construction} gives the details of the scalar reduction and the branch construction. We use this equation to derive conditions for the existence of noncollinear equilibria.

Fix $2\le k\le n$ and assume an aligned prefix, $x_1=\cdots=x_{k-1}=u$. The preceding memory is
\begin{equation}\label{eq:prefix-memory}
 M_j=b(u)\sum_{m=0}^{j-1}\mathsf A(u)^m uu^\top,
 \qquad 1\le j<k.
\end{equation}
Writing $x$ for the $k$th token, define
\begin{equation}
 \begin{aligned}
 a(x)&=\frac{k-1}{e^{\beta(1-u^\top x)}+k-1},\\
 \ell(x)&=x^\top\mathsf A(x)M_{k-1}u,\\
f(x,\alpha)&=\alpha\ell(x)+(1-\alpha)a(x).
 \end{aligned}
\end{equation}
Here $a$ and $\ell$ are the softmax and memory coefficients along $u$, respectively.

\begin{lemma}
\label{lem:reduction}
Fix $2\le k\le n$. The conditions $x_j=u$ for $j<k$ define an invariant submanifold of \eqref{eq:ode}. On this submanifold, the memory is given by \eqref{eq:prefix-memory}, and
\begin{equation}\label{eq:reduced}
 \dot x_k=f(x_k,\alpha)\mathcal P_{x_k}u.
\end{equation}
\end{lemma}

For $x_k\ne\pm u$, \eqref{eq:reduced} gives the scalar balance condition $f(x_k,\alpha)=0$.

\subsubsection{The Noncollinear Branch}
Consider the configuration
\begin{equation}\label{eq:antipodal-state}
 U_k=(\underbrace{u,\ldots,u}_{k-1},-u,
      \underbrace{u,\ldots,u}_{n-k}).
\end{equation}
We call $U_k$ the \emph{antipodal equilibrium} at position $k$. It is an equilibrium for every mixing coefficient. If a branch of equilibria with an aligned prefix and
$x_k\neq\pm u$ approaches $U_k$, its limiting parameter
must satisfy $f(-u,\alpha)=0$. Since $a(-u)>0$, the condition $\ell(-u)<0$ ensures that the memory and softmax contributions balance at an interior mixing parameter
\begin{equation}\label{eq:threshold}
 \alpha_c=\frac{a(-u)}{a(-u)-\ell(-u)}
 \in(0,1),\quad f(-u,\alpha_c)=0.
\end{equation}
Theorem~\ref{thm:noncollinear-branch} constructs a branch approaching $U_k$ as $\alpha\uparrow\alpha_c$. Here $\nabla_S$ denotes the gradient on $\Sph^{d-1}$.

\begin{theorem}[Noncollinear equilibrium branch]
\label{thm:noncollinear-branch}
Fix $2\le k\le n$ and suppose that $\ell(-u)<0$ and $\nabla_S\ell(-u)\neq0$. Assume in addition that, for every $i>k$, all eigenvalues of the diagonal block $J_{ii}(U_k,\alpha_c)$ have negative real parts. Then there exists a branch of rank-two equilibria $\overline{X}(\alpha)$ satisfying $\overline{X}(\alpha)\to U_k$ as $\alpha\uparrow\alpha_c$. For each $\alpha<\alpha_c$ sufficiently close to $\alpha_c$, the equilibria in a neighborhood of $\overline{X}(\alpha)$ form a $(d-2)$-dimensional $C^2$ manifold consisting of rank-two configurations.
\end{theorem}

The proof of Theorem~\ref{thm:noncollinear-branch} begins with a noncollinear solution for the $k$th token. We then solve for the remaining tokens and show that they all lie in the plane spanned by $u$ and $x_k$.

Linearizing \eqref{eq:reduced} at a noncollinear zero of $f$ gives the transverse eigenvalue in the direction $\mathcal P_xu$, as shown in Appendix~\ref{app:attraction}. Using the softmax derivative from Appendix~\ref{app:construction}, we obtain
\begin{equation}\label{eq:transverse-eigenvalue}
 \begin{aligned}
 \lambda(x,\alpha)
 &=\nabla_S f(x,\alpha)^\top\mathcal P_xu\\
 &=\alpha \nabla_S\ell(x)^\top\mathcal P_xu
 +(1-\alpha)\beta a(x)(1-a(x))\|\mathcal P_xu\|^2.
 \end{aligned}
\end{equation}

\begin{lemma}
\label{lem:scalar-branch}
If $\ell(-u)<0$ and $\nabla_S\ell(-u)\ne0$, there is a $C^2$ curve $\overline{x}_k(\alpha)\to-u$ such that, for $\alpha<\alpha_c$ close to $\alpha_c$,
\begin{equation}\label{eq:branch-sign}
 f(\overline{x}_k(\alpha),\alpha)=0,
 \quad \lambda(\overline{x}_k(\alpha),\alpha)<0.
\end{equation}
\end{lemma}

With the first $k-1$ tokens fixed at $u$, Lemma~\ref{lem:scalar-branch} gives a noncollinear equilibrium branch for the $k$th token. The next lemma shows when $x_k$ and $\alpha$ uniquely determine the remaining equilibrium positions near $U_k$.

\begin{lemma}
\label{lem:remaining-tokens}
Suppose that $J_{ii}(U_k,\alpha_c)$ is invertible for every $i>k$. With $x_j=u$ for $j<k$, the equilibrium equations for the tokens after position $k$ have a unique solution near $(u,\ldots,u)$ whenever $(x_k,\alpha)$ is sufficiently close to $(-u,\alpha_c)$. These equilibrium positions define a $C^2$ map
\[
(x_{k+1},\ldots,x_n)=\Psi(x_k,\alpha),
\]
satisfying $\Psi(-u,\alpha_c)=(u,\ldots,u)$.
\end{lemma}

Near the zero in Lemma~\ref{lem:scalar-branch}, $f(\cdot,\alpha)=0$ defines a $(d-2)$-dimensional manifold on the sphere. By Lemma~\ref{lem:remaining-tokens}, the remaining tokens form a graph over this manifold, so the dimension stays $d-2$.

To determine the rank of the completed equilibrium, isolate the contribution from preceding tokens in \eqref{eq:expanded}:
\begin{equation}\label{eq:previous-field}
 \begin{aligned}
 W_i(X,\alpha)&=\sum_{j<i}
 [\alpha\ell_{ij}(X)+(1-\alpha)a_{ij}(X)]x_j,\\
 F_i(X,\alpha)&=\mathcal P_{x_i}W_i(X,\alpha).
 \end{aligned}
\end{equation}
At equilibrium, a nonzero $W_i$ forces $x_i$ into the span of its predecessors, yielding the following rank criterion.

\begin{lemma}\label{lem:rank-two}
Let $X=(u,\ldots,u,x_k,\ldots,x_n)$ be an equilibrium with $x_k\ne\pm u$. If $W_i(X,\alpha)\ne0$ for $i>k$, then
\begin{equation}\label{eq:equilibrium-plane}
 \operatorname{span}\{x_1,\ldots,x_n\}
 =\operatorname{span}\{u,x_k\},\quad \operatorname{rank}X=2.
\end{equation}
\end{lemma}
\begin{proof}
Equation \eqref{eq:previous-field} gives $W_i(X,\alpha)=(x_i^\top W_i(X,\alpha))x_i$ at equilibrium. When $W_i\ne0$, this identity places $x_i$ in the span of its predecessors. Induction gives \eqref{eq:equilibrium-plane}. The vectors $u$ and $x_k$ are independent. Write $\sigma_j(X)$ for the $j$th largest singular value of $X$. The min--max principle applied to $X^\top X\succeq uu^\top+x_kx_k^\top$ gives
\begin{equation}\label{eq:singular-value-bound}
 \sigma_2(X)^2\ge1-|u^\top x_k|>0.
\end{equation}
\end{proof}

The equilibria of Theorem~\ref{thm:noncollinear-branch} have exactly two clusters at $u$ and $x_n$ when $k=n$, and may have additional clusters in the plane $\operatorname{span}\{u,x_k\}$ when $k<n$.

\subsection{Explicit Conditions for Three Memory Rules}\label{sec:memory-rules}

For the three memory rules in Proposition~\ref{prop:pure-memory}, we give sufficient conditions for local attraction of the rank-two equilibrium manifolds. These conditions concern the anisotropy of the memory matrix or the state dependence of the gates. Appendix~\ref{app:rules} gives the proof.

\Needspace{8\baselineskip}
\begin{proposition}
\label{prop:memory-rules}
For $\alpha<\alpha_c$ sufficiently close to $\alpha_c$, there exists a locally attracting $(d-2)$-dimensional manifold of rank-two equilibria in each of the following cases.
\begin{enumerate}[label=\arabic*.,ref=\arabic*,font=\normalfont,itemsep=2pt,topsep=3pt]
\item \textit{Constant matrix memory.} $Au\notin\operatorname{span}\{u\}$.
\item \textit{State-dependent scalar forgetting.} $\nabla_S\gamma(-u)\ne0$.
\item \label{case:gated-delta}\textit{Gated delta rule.} $\nabla_S\delta(-u)\ne0$.
\end{enumerate}
\end{proposition}

The construction interval may depend on the position $k$ and the fixed model data.

\section{Stability and Convergence}\label{sec:attraction}
We prove that the rank-two manifolds constructed in Section~\ref{sec:geometry} attract nearby trajectories. Each such trajectory converges to a single equilibrium and thus avoids rank-one collapse. We then examine how the limiting geometry and the rate of convergence change near the antipodal threshold.

A matrix is \emph{Hurwitz} if all its eigenvalues have strictly negative real parts \cite{khalil2002}. At an equilibrium with an aligned prefix of length $k-1$, the diagonal blocks for $2\le i<k$ are Hurwitz by \eqref{eq:aligned-jacobian}. The stability analysis therefore reduces to the transverse eigenvalue $\lambda$ in \eqref{eq:transverse-eigenvalue} at position $k$ and the diagonal Jacobian blocks at positions $i>k$. Throughout this section, we study convergence to noncollinear equilibria under the following assumption.

\begin{assumption}\label{ass:local-attraction}
Fix $2\le k\le n$ and $\alpha_0\in[0,1]$, and let $\overline{X}=(u,\ldots,u,\overline{x}_k,\ldots,\overline{x}_n)$ be an equilibrium at $\alpha_0$ with $\overline{x}_k\neq\pm u$. At this equilibrium, the scalar derivative satisfies $\lambda(\overline{x}_k,\alpha_0)<0$. For every $i>k$, the diagonal Jacobian block $J_{ii}(\overline{X},\alpha_0)$ is Hurwitz.
\end{assumption}

\subsection{Local Attraction of Equilibrium Manifolds}
\label{sec:local-attraction}
For a set $E\subseteq\Mu$, write $\operatorname{dist}_\infty(X,E)=\inf_{Y\in E}\|X-Y\|_\infty$.

\begin{theorem}[Convergence to an individual equilibrium]
\label{thm:local-convergence}
Under Assumption \ref{ass:local-attraction}, for each $\alpha\in[0,1]$ sufficiently close to $\alpha_0$, the equilibria near $\overline X$ form a $(d-2)$-dimensional $C^2$ manifold $\mathcal E_\alpha$. Every trajectory starting sufficiently close to $\overline X$ converges to some $X_\infty\in\mathcal E_\alpha$, with
\begin{equation}\label{eq:noncollinear-convergence}
 \|X(t)-X_\infty\|_\infty
 \le Ce^{-\eta t}\operatorname{dist}_\infty
 (X(0),\mathcal E_\alpha),\quad t\ge0.
\end{equation}
The initial neighborhood and constants $C,\eta>0$ can be chosen uniformly for $\alpha\in[0,1]$ near $\alpha_0$.
\end{theorem}

For $d>2$, the equilibrium manifold has positive dimension, and different nearby initial configurations may converge to different equilibria. Since every point on the manifold is itself an equilibrium, no individual equilibrium can attract all sufficiently close initial configurations, although the manifold as a whole is locally attracting. For $d=2$, the local equilibrium manifold reduces to an isolated equilibrium that attracts all sufficiently close trajectories.

The proof of Theorem~\ref{thm:local-convergence} begins with the geometry of the local equilibrium manifold. Appendix~\ref{app:attraction} gives the proof, together with those of the next three results.

\begin{lemma}\label{lem:local-manifold}
Under Assumption \ref{ass:local-attraction}, all nearby equilibria form $(d-2)$-dimensional $C^2$ manifolds $\mathcal E_\alpha$, depending $C^2$-smoothly on $\alpha$ near $\alpha_0$.
\end{lemma}

The vector field vanishes on $\mathcal E_\alpha$, so tangent vectors lie in the kernel of $J$. Proposition~\ref{prop:transverse-spectrum} shows that all transverse modes decay exponentially.

\begin{proposition}\label{prop:transverse-spectrum}
At each nearby equilibrium, $\ker J=T_X\mathcal E_\alpha$. All nonzero eigenvalues have negative real parts. For $d>2$, zero is semisimple. For $d=2$, the Jacobian is Hurwitz.
\end{proposition}

The preceding proposition identifies the decaying directions in the linearized dynamics. To establish convergence for the nonlinear system, we must control both the approach to the equilibrium manifold and the changes in position along it during that approach.

For this purpose, use the local coordinates from Lemma~\ref{lem:local-manifold} to represent $\mathcal E_\alpha$ by $y=0$. Here $z\in\R^{d-2}$ parametrizes the equilibria, while $y$ describes displacement from the equilibrium manifold. Writing $F_z$ and $F_y$ for the coordinate components of $F$, we have
\begin{equation}\label{eq:adapted-dynamics}
 \begin{aligned}
  \dot z&=F_z(z,y),\\
  \dot y&=F_y(z,y).
 \end{aligned}
\end{equation}
The dependence of $F_z$ and $F_y$ on $\alpha$ is suppressed in the notation. Since every point with $y=0$ is an equilibrium, we have $F_z(z,0)=F_y(z,0)=0$. Differentiating these identities with respect to $z$ gives $D_zF_z(z,0)=D_zF_y(z,0)=0$. Consequently, at the reference point $(z,y,\alpha)=(0,0,\alpha_0)$, the Jacobian has
the form $\begin{pmatrix}
  0&D_yF_z(0,0)\\
  0&J_y
 \end{pmatrix}$,
where $J_y=D_yF_y(0,0)$. The matrix $J_y$ governs the linearized evolution of $y$ and is Hurwitz by Proposition~\ref{prop:transverse-spectrum}. To measure the decay of $y$, choose a symmetric positive definite matrix $P$ satisfying
$J_y^\top P+PJ_y=-I$, 
and define the quadratic Lyapunov function $\|y\|_P^2=y^\top Py$. Along the linear equation $\dot y=J_y y$, this function satisfies
\[
 \frac{d}{dt}\|y\|_P^2
 =y^\top(J_y^\top P+PJ_y)y
 =-\|y\|^2.
\]
This identity provides the starting point for controlling the nonlinear terms near the reference equilibrium.

The following lemma shows that trajectories starting sufficiently close to the reference equilibrium remain in this coordinate neighborhood, with both $\|y(t)\|_P$ and $\|\dot z(t)\|$ decaying exponentially. The first estimate describes the approach to $\mathcal E_\alpha$. The second makes the remaining changes in $z(t)$ integrable in time, which will imply convergence to a single equilibrium on the manifold.
\begin{lemma}\label{lem:normal-decay}
Solutions starting sufficiently close to the reference equilibrium remain in the coordinate neighborhood and satisfy
\begin{equation}\label{eq:normal-decay}
 \|y(t)\|_P\le e^{-\eta t}\|y(0)\|_P,\quad
 \|\dot z(t)\|\le L e^{-\eta t}\|y(0)\|_P,\quad t\ge0,
\end{equation}
with a common initial neighborhood and constants $\eta,L>0$ for $\alpha$ near $\alpha_0$.
\end{lemma}

Applied to the branch of Theorem~\ref{thm:noncollinear-branch}, this criterion gives locally attracting equilibrium manifolds.
\begin{corollary}[Local attraction of the constructed rank-two manifolds]
\label{cor:branch-attraction}
Under the assumptions of Theorem~\ref{thm:noncollinear-branch}, for each $\alpha<\alpha_c$ sufficiently close to $\alpha_c$, the constructed rank-two equilibrium manifold $\mathcal E_\alpha$ is locally attracting. Every trajectory starting sufficiently close to the selected equilibrium on the branch converges to an individual equilibrium $X_\infty\in\mathcal E_\alpha$ and satisfies \eqref{eq:noncollinear-convergence}.
\end{corollary}
\begin{proof}
Lemma~\ref{lem:scalar-branch} gives $\lambda<0$ along the selected branch. By the assumptions of Theorem~\ref{thm:noncollinear-branch}, the diagonal blocks $J_{ii}(U_k,\alpha_c)$ are Hurwitz for every $i>k$. Since the constructed branch converges to $U_k$ as $\alpha\uparrow\alpha_c$, these blocks remain Hurwitz along the branch by continuity. The conclusion follows from Theorem~\ref{thm:local-convergence}.
\end{proof}

By Corollary~\ref{cor:branch-attraction}, the second singular value of the token matrix converges to a strictly positive limit for an open set of initial configurations.

For general noncollinear equilibria covered by Theorem~\ref{thm:local-convergence}, the rank-two property of the limiting configurations follows from the nonvanishing condition in the rank-two criterion.

\begin{corollary}[Rank-two limits]
\label{cor:rank-two-limits}
Under the assumptions of Theorem~\ref{thm:local-convergence}, if $W_i(\overline{X},\alpha_0)\ne0$ for every $i>k$, then every nearby equilibrium and every limiting configuration of the trajectories in Theorem~\ref{thm:local-convergence} has rank two.
\end{corollary}
\begin{proof}
By continuity, the nonvanishing condition and the noncollinearity of the $k$th token persist at all nearby equilibria. The rank-two criterion therefore yields the conclusion.
\end{proof}

The local convergence result established for the continuous-depth dynamics can also be extended to the normalized residual layers, provided that the residual step size preserves transverse stability of the equilibrium manifold.
\begin{remark}\label{rem:residual-layers}
For sufficiently small positive step sizes, the equilibria of Theorem~\ref{thm:local-convergence} and Corollary~\ref{cor:branch-attraction} remain fixed, and nearby layer iterates converge geometrically to one of them. The step-size bound may shrink near the antipodal threshold.

Indeed, for sufficiently small $h>0$, normalization
preserves each equilibrium, and the transverse derivative
of the layer map in the coordinates of (4.2) satisfies
$B_h=I+hJ_y+O(h^2)$. Thus
$B_h^\top P B_h-P=-hI+O(h^2)\prec0$.
By continuity, the transverse displacement contracts
locally, while the tangential increments are summable.
The discrete analogue of Lemma~4.5 then gives geometric
convergence to an individual equilibrium.
\end{remark}

\subsection{Antipodal Transition and Critical Scaling}

We now examine how the stability of the antipodal equilibrium $U_k$ changes across the critical mixing parameter $\alpha_c$ and quantify the geometric and dynamical degeneration of the constructed noncollinear branch as $\alpha\uparrow\alpha_c$. The linearization at $U_k$ and the expansions along the branch are derived in Appendix~\ref{app:threshold}.

\begin{proposition}
\label{prop:antipodal-stability}
Suppose that $\ell(-u)<0$ and let $\alpha_c$ be defined by \eqref{eq:threshold}. The equilibrium $U_k$ is unstable for $\alpha<\alpha_c$. For $\alpha>\alpha_c$, it is locally exponentially stable if all diagonal blocks $J_{ii}(U_k,\alpha)$ with $i>k$ are Hurwitz. In particular, under the assumptions of Theorem~\ref{thm:noncollinear-branch}, $U_k$ is locally exponentially stable for $\alpha>\alpha_c$ sufficiently close to $\alpha_c$.
\end{proposition}

For all three rules, the proof of Proposition~\ref{prop:memory-rules} gives $\ell(-u)<0$ and positive later memory coefficients independently of the directional conditions. It follows from Proposition~\ref{prop:antipodal-stability} that $U_k$ is locally exponentially stable for every $\alpha\in(\alpha_c,1]$.

We next quantify how the geometry and transverse stability of the constructed branch change as $\alpha\uparrow\alpha_c$. For the branch $\overline{X}(\alpha)$ constructed in Theorem~\ref{thm:noncollinear-branch} using Lemma~\ref{lem:scalar-branch}, define its parameter and state sensitivities at the threshold by
\[
 \begin{aligned}
 c_\alpha&=-\partial_\alpha f(-u,\alpha_c)
          =a(-u)-\ell(-u)>0,\\
 c_x&=\|\nabla_S f(-u,\alpha_c)\|
      =\alpha_c\|\nabla_S\ell(-u)\|>0.
 \end{aligned}
\]
Let $\theta(\alpha)$ denote the angle between $\overline{x}_k(\alpha)$ and $-u$. Here $\Theta(\alpha_c-\alpha)$ denotes upper and lower bounds by positive constant multiples of $\alpha_c-\alpha$.

\begin{proposition}\label{prop:critical-scaling}
As $\alpha\uparrow\alpha_c$, the selected branch satisfies
\begin{equation}\label{eq:critical-scaling}
 \begin{aligned}
 \theta(\alpha)
 &=\frac{c_\alpha}{c_x}(\alpha_c-\alpha)
   +O((\alpha_c-\alpha)^2),\\
 \lambda(\overline{x}_k(\alpha),\alpha)
 &=-c_\alpha(\alpha_c-\alpha)+O((\alpha_c-\alpha)^2),\\
 \sigma_2(\overline{X}(\alpha))&=\Theta(\alpha_c-\alpha).
 \end{aligned}
\end{equation}
\end{proposition}
If $k=n$, the singular-value expansion is more precisely
\begin{equation}\label{eq:last-token-expansion}
 \sigma_2(\overline{X}(\alpha))
 =\sqrt{\frac{n-1}{n}}\,\frac{c_\alpha}{c_x}(\alpha_c-\alpha)
 +O((\alpha_c-\alpha)^2).
\end{equation}

All other transverse eigenvalues remain uniformly separated from the imaginary axis as $\alpha\uparrow\alpha_c$. Consequently, the slowest transverse linear decay rate is $-\lambda=c_\alpha(\alpha_c-\alpha)+O((\alpha_c-\alpha)^2)$. For each fixed $\alpha$ on the branch and any $0<\eta<-\lambda$, the transverse linearization $J_y$ satisfies that $J_y+\eta I$ is Hurwitz. Hence there exists a positive definite matrix $P$ with
\[
 J_y^\top P+PJ_y=-I-2\eta P.
\]
Applying Lemma~\ref{lem:normal-decay} with this Lyapunov matrix and a sufficiently small neighborhood yields \eqref{eq:noncollinear-convergence} with rate $\eta$.

By Proposition~\ref{prop:critical-scaling}, the second singular value and the slowest transverse decay rate both vanish linearly in $\alpha_c-\alpha$ as the constructed branch approaches rank one.

\section{Numerical Experiments}\label{sec:numerics}
In the first three experiments, we use the gated delta rule with $u=e_1$, $\beta=1$, and
\begin{equation}\label{eq:delta-example-rule}
 \begin{aligned}
 \mathsf A(x)&=0.8[I-\delta(x)xx^\top],\\
 \delta(x)&=0.5-0.3\tanh(2e_2^\top x),\quad b(x)=\delta(x).
 \end{aligned}
\end{equation}
The gate satisfies $0.2<\delta(x)<0.8$ and $\nabla_S\delta(-u)=-0.6e_2\ne0$, as required in case~\ref{case:gated-delta} of Proposition~\ref{prop:memory-rules}.

In the first two experiments, we take $n=d=k=3$ and fix $x_1=x_2=u$, so that the dynamics reduce to the evolution of $x_3$ on the unit sphere. We first examine the geometry and local attraction of the noncollinear equilibrium manifold, and then restrict the dynamics to the invariant great circle in $\operatorname{span}\{e_1,e_2\}$ to study the stability transition and attraction basins.

\subsection{Noncollinear Equilibrium Manifolds on the Sphere}

With the first two tokens fixed at $u$, the memory recurrence gives $M_2=0.7uu^\top$. Writing $x=x_3\in\Sph^2$ and $\gamma(x)=0.8(1-\delta(x))$, the scalar coefficients in Lemma~\ref{lem:reduction} become
\begin{equation}
 \begin{aligned}
 \ell(x)&=0.7\gamma(x)u^\top x,\qquad
 a(x)=\frac{2}{e^{1-u^\top x}+2},\\
 f(x,\alpha)&=0.7\alpha\gamma(x)u^\top x+(1-\alpha)a(x).
 \end{aligned}
\end{equation}
The reduced dynamics are $\dot x=f(x,\alpha)\mathcal P_xu$.

We first examine the noncollinear equilibrium configurations at $\alpha=0.405$, which are determined by $f(x,\alpha)=0$ and $\|x\|=1$. Writing $y=e_2^\top x$ and $z=e_3^\top x$, the balance equation determines $\gamma(x)$, and hence $y$, as a function of $u^\top x$. The spherical constraint then gives $z=\pm\sqrt{1-(u^\top x)^2-y^2}$, yielding a closed equilibrium curve. Its transverse eigenvalue \eqref{eq:transverse-eigenvalue} is
\begin{equation}
 \begin{aligned}
 \lambda(x,\alpha)
 ={}&0.7\alpha\bigl[\gamma(x)\|\mathcal P_xu\|^2
       -0.48(u^\top x)^2y\operatorname{sech}^2(2y)\bigr]\\
 &+(1-\alpha)a(x)(1-a(x))\|\mathcal P_xu\|^2.
 \end{aligned}
\end{equation}
The equilibrium curve is sampled at $2401$ points and classified according to the sign of $\lambda$.

\begin{figure}[!tbp]
 \centering
 \includegraphics[width=0.8\linewidth]{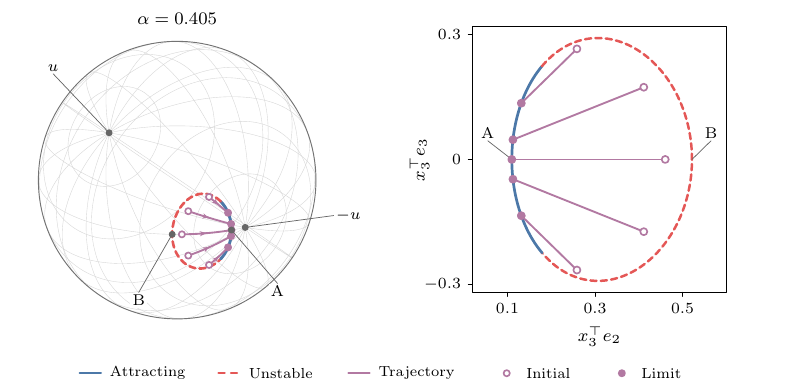}
 \caption{Noncollinear equilibrium curve and trajectories under the gated delta rule \eqref{eq:delta-example-rule} with $n=d=k=3$ and $\alpha=0.405$. Blue solid and red dashed arcs denote attracting and unstable equilibria, respectively. Open and filled markers indicate initial and limiting states. Points A and B correspond to the intersections with the invariant great circle in Figure~\ref{fig:delta-phase}.}
 \label{fig:equilibrium-curve}
\end{figure}

Figure~\ref{fig:equilibrium-curve} shows the equilibrium curve together with five trajectories starting from different initial states. The blue arcs with $\lambda<0$ are locally attracting, whereas the red arcs with $\lambda>0$ are transversely unstable. To examine the convergence toward the attracting arcs, we use the spherical parametrization
\begin{equation}\label{eq:spherical-coordinates}
 x=q(\theta,\phi)
 =(\cos\theta,\sin\theta\cos\phi,\sin\theta\sin\phi)^\top,
\end{equation}
under which the dynamics reduce to $\dot{\theta}=-\sin\theta\,f(x,\alpha)$ and $\dot{\phi}=0$. The trajectories are computed using an adaptive eighth-order Runge--Kutta method (DOP853), with relative and absolute tolerances of $2\times10^{-12}$ and $2\times10^{-14}$, respectively, and their limits are independently verified using the Cartesian dynamics obtained from the full memory recurrence.

As shown in Figure~\ref{fig:equilibrium-curve}, different initial conditions converge to different points on the attracting equilibrium curve, consistent with Theorem~\ref{thm:local-convergence}. Each limiting configuration $(u,u,x_3)$ has rank two and consists of two noncollinear clusters, demonstrating that the hybrid dynamics can preserve distinct token directions as depth increases.

\subsection{Stability Transitions and Attraction Basins}
\label{sec:delta-phase}

To examine how the equilibrium structure changes with $\alpha$, we restrict the dynamics to the invariant great circle $x_3=(\cos\theta,\sin\theta,0)^\top$, where $0\le\theta<2\pi$. The dynamics and the noncollinear equilibrium branch are given by
\begin{equation}\label{eq:delta-circle-branch}
 \dot\theta=-\sin\theta\,f(x_3,\alpha),\quad
 \alpha(\theta)=\frac{a(x_3)}
 {a(x_3)-0.7\gamma(x_3)\cos\theta}.
\end{equation}
For $0<\alpha<1$, the noncollinear branch lies in $\pi/2<\theta<3\pi/2$, excluding $\theta=\pi$. Minimizing $\alpha(\theta)$ gives the fold threshold $\alpha_f$, which is also obtained by solving $f=0$ and $\partial_\theta f=0$. Together with the antipodal threshold defined in \eqref{eq:threshold}, we obtain
\begin{equation}\label{eq:fold-and-threshold}
 \begin{aligned}
 \theta&\approx2.818245,\quad
 \alpha_f\approx0.384579,\\
 \alpha_c&=\frac{2/(e^2+2)}{2/(e^2+2)+0.28}
 \approx0.432065.
 \end{aligned}
\end{equation}

\begin{figure}[!tbp]
 \centering
 \includegraphics[width=0.8\linewidth]
 {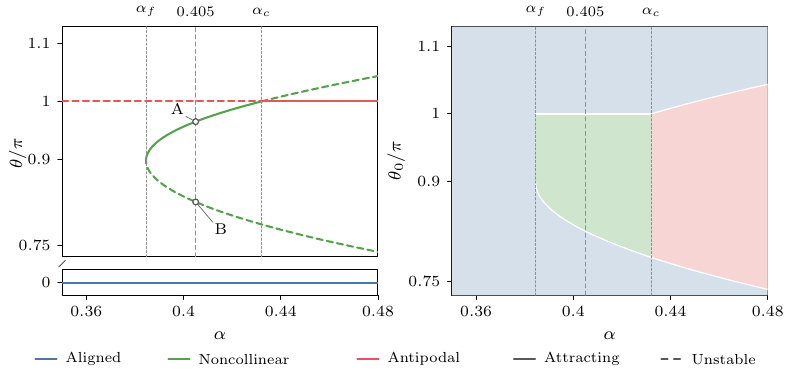}
 \caption{Equilibrium branches and attraction basins for the three-token system in Figure~\ref{fig:equilibrium-curve}. Left: solid and dashed lines denote attracting and unstable equilibria, respectively. Right: blue, green, and red regions indicate convergence to aligned, noncollinear, and antipodal configurations, respectively. Vertical lines mark $\alpha_f$, $\alpha=0.405$, and $\alpha_c$.}
 \label{fig:delta-phase}
\end{figure}

The left panel of Figure~\ref{fig:delta-phase} shows the equilibrium branches and their stability. For $\alpha_f<\alpha<\alpha_c$, an attracting noncollinear branch coexists with the fully aligned equilibrium. At $\alpha=0.405$, the attracting and unstable equilibria are located at $\theta\approx3.031415$ and $\theta\approx2.593062$, corresponding to points A and B in Figure~\ref{fig:equilibrium-curve}. These equilibria are isolated on the great circle but belong to the equilibrium curve on the sphere. As $\alpha\uparrow\alpha_c$, the attracting branch approaches $-u$, which becomes locally attracting for $\alpha>\alpha_c$, while complete alignment remains locally attracting throughout.

The right panel of Figure~\ref{fig:delta-phase} shows how the limiting configuration depends on both the mixing parameter $\alpha$ and the initial angle $\theta_0$. The attraction basins are determined by the scalar equilibria and the sign of $\dot\theta$ between them, and verified by numerical integration away from the basin boundaries. Below $\alpha_f$, there is no attracting noncollinear equilibrium, whereas for $\alpha_f<\alpha<\alpha_c$, initial configurations in the green region converge to noncollinear equilibria. Above $\alpha_c$, the red region corresponds to convergence to the antipodal configuration. These results characterize the attraction basins on the invariant great circle with the first two tokens fixed, rather than those of the full system.

We further verify the critical scaling laws established in Proposition~\ref{prop:critical-scaling}. Along the attracting branch approaching $-u$, the angle from $-u$ is $\pi-\theta$ in the present coordinates. Here $c_\alpha=2/(e^2+2)+0.28$ and $c_x=0.336\alpha_c$. The theoretical predictions are therefore
\[
 \frac{-\lambda}{\alpha_c-\alpha}\to c_\alpha,\quad
 \frac{\sigma_2}{\alpha_c-\alpha}
 \to\sqrt{\frac{2}{3}}\frac{c_\alpha}{c_x}.
\]
We sample $\alpha_c-\alpha$ from $10^{-2}$ to $10^{-4}$. At $\alpha_c-\alpha=10^{-4}$, the numerical ratios are $0.492889$ and $2.774189$, compared with their theoretical limits $0.493014$ and $2.772844$, respectively. Both relative errors are below $0.05\%$, confirming the predicted linear scaling of the transverse decay rate and the second singular value.

\subsection{Rank-Two Convergence in the Full Token System}
\label{sec:delta-continuous}

In the previous experiments, the first two tokens were fixed at $u$ to simplify the dynamics. We now consider the full system with $n=5$ and $d=3$, allowing all tokens except the first to evolve freely under the gated delta rule \eqref{eq:delta-example-rule}. To compare the effects of softmax attention and recurrent memory, we use the same initial configuration
\begin{equation}\label{eq:delta-initial-state}
 X^0=\bigl(u,q(0.9,1.5),q(\pi-0.45,0),
 q(1.8,-1.1),q(2.2,1.5)\bigr),
\end{equation}
with $q$ as in \eqref{eq:spherical-coordinates}. We consider three mixing parameters: $\alpha=0$ (pure softmax), $\alpha=0.405$ (hybrid attention), and $\alpha=1$ (pure memory). The dynamics are integrated using LSODA with relative and absolute tolerances of $3\times10^{-11}$ and $3\times10^{-13}$, respectively. The numerical limits are evaluated at depth $6000$ for the hybrid case and $300$ for the two pure components.

\begin{figure}[!tbp]
 \centering
 \includegraphics[width=\linewidth]
 {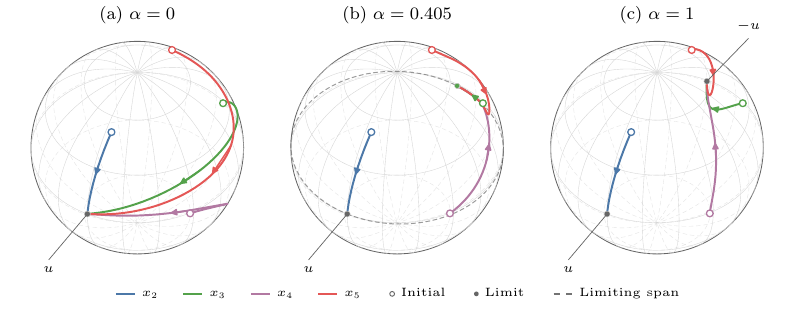}
 \caption{Token trajectories for $\alpha=0,0.405,1$ from the common initial configuration \eqref{eq:delta-initial-state}. Open and filled markers denote initial and limiting states, respectively. The dashed great circle in (b) indicates the limiting two-dimensional subspace.}
 \label{fig:delta-trajectories}
\end{figure}

Figure~\ref{fig:delta-trajectories} shows the token trajectories and their limiting configurations for the three mixing parameters. Under pure softmax attention, all tokens converge to $u$, whereas under pure memory, the tokens converge to the antipodal configuration $(u,u,-u,-u,-u)$. Both limiting configurations have rank one. In contrast, the hybrid dynamics produce a noncollinear configuration in which the first two tokens converge to $u$ and the remaining tokens lie in the plane spanned by $u$ and the limiting third token. The resulting equilibrium satisfies the stability and rank conditions of Theorem~\ref{thm:local-convergence} and Corollary~\ref{cor:rank-two-limits} numerically, demonstrating that rank-two convergence can occur without fixing the preceding tokens at their equilibrium positions.

\begin{figure}[!tbp]
 \centering
 \includegraphics[width=0.8\linewidth]
 {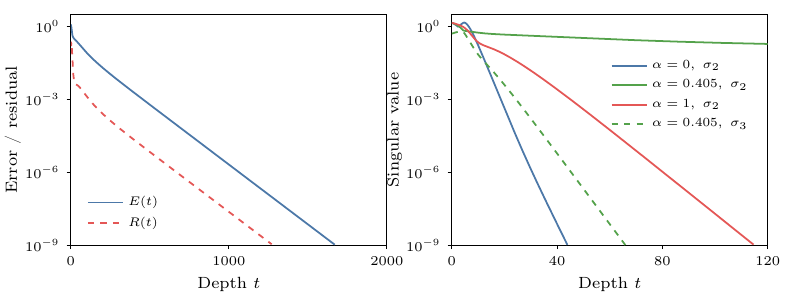}
 \caption{Convergence and singular-value evolution. Left: error $E(t)$ and residual $R(t)$ for the hybrid dynamics, shown above $10^{-9}$. Right: $\sigma_2$ for all three mixing parameters and $\sigma_3$ for the hybrid case.}
 \label{fig:delta-convergence}
\end{figure}

We measure the distance to the numerical equilibrium and the residual of the vector field by
\[
 E(t)=\max_i\|x_i(t)-\widehat{x}_i\|,\quad
 R(t)=\max_i\|F_i(X(t),\alpha)\|,
\]
where $\widehat{x}_i$ denotes the numerical limiting position of the $i$th token. As shown in the left panel of Figure~\ref{fig:delta-convergence}, both quantities exhibit exponential decay in the hybrid case, consistent with Theorem~\ref{thm:local-convergence}.

The right panel of Figure~\ref{fig:delta-convergence} shows how the singular values of the token matrix evolve. For both pure softmax and pure memory, the second singular value decays to zero. In the hybrid case, however, the second singular value approaches approximately $0.1255$, while the third decays to zero, providing numerical evidence of convergence to a rank-two configuration.

\subsection{Token geometry in pretrained models}\label{sec:pretrained-rank}
\begingroup
\setlength{\emergencystretch}{2em}
In the preceding experiment, the second singular value of the token matrix decays to zero under pure softmax attention but approaches a positive limit under the hybrid dynamics. To investigate whether a similar difference appears at finite depth, we compare a pretrained Mamba-2 hybrid with a Transformer of comparable size. For each model, we measure how much closer the token matrix comes to rank one between the embedding layer and the final block.

We use two publicly available checkpoints from the same model family. Both models have approximately 2.7 billion parameters and a hidden dimension of 2560, and both were pretrained on 300 billion tokens from the Pile. The hybrid (\texttt{state-spaces/\allowbreak mamba2attn-2.7b}) interleaves six attention blocks with Mamba-2 recurrent blocks for a total of 64 blocks. Our theoretical model mixes attention and recurrent memory at every layer, whereas the pretrained hybrid includes attention in only six of its 64 blocks; we therefore use it as a practical pretrained analogue of the mixed dynamics rather than an exact architectural realization. The Transformer (\texttt{state-spaces/\allowbreak transformerpp-2.7b}) has 32 attention blocks. To compare the models across depth, we use the relative depth $\ell/L$, where $L$ is the total number of blocks in each model.

From the raw WikiText-2 test split, we select the first 16 articles with at least 256 tokens of body text. Both models receive the same first 256 tokens of body text from each article. For each passage, we record the token embeddings at $\ell=0$ and the residual stream after each complete block at $\ell>0$. We normalize each token vector to unit Euclidean norm and arrange the vectors as the rows of $X_\ell\in\mathbb{R}^{256\times 2560}$.

Since $\|X_\ell\|_F^2=256$ at every depth, we can compare $\sigma_2(X_\ell)$ across layers and models on a common scale. We measure the distance to rank one by $r_\ell=\sigma_2(X_\ell)/\sigma_1(X_\ell)$, the relative error of the best rank-one approximation to $X_\ell$ in the spectral norm. A smaller $r_\ell$ means that a single direction approximates the token vectors more closely. As a complementary measure of alignment, we average the absolute cosine similarity over all pairs of distinct token positions. This average equals one precisely when all token vectors are collinear.

Figure~\ref{fig:pretrained-rank} shows that the two models have similar median second singular values at the embedding layer (3.84 for the hybrid and 3.82 for the Transformer). At the final block, the corresponding medians are 3.41 and 2.29.

The hybrid starts with a lower median singular-value ratio (0.614 versus 0.710) but ends with a higher one (0.247 versus 0.160). On each of the 16 passages, the hybrid has both a larger final ratio $r_L$ and a smaller decrease $r_0-r_L$ from the embedding layer to the final block. The median alignment at the final block is also lower for the hybrid (0.750 versus 0.791).

These observations are consistent with weaker rank collapse in the hybrid at finite depth. Since the two models differ in both depth and block structure, the comparison cannot isolate the contribution of recurrent memory.

\begin{figure}[!tbp]
 \centering
 \includegraphics[width=\linewidth]{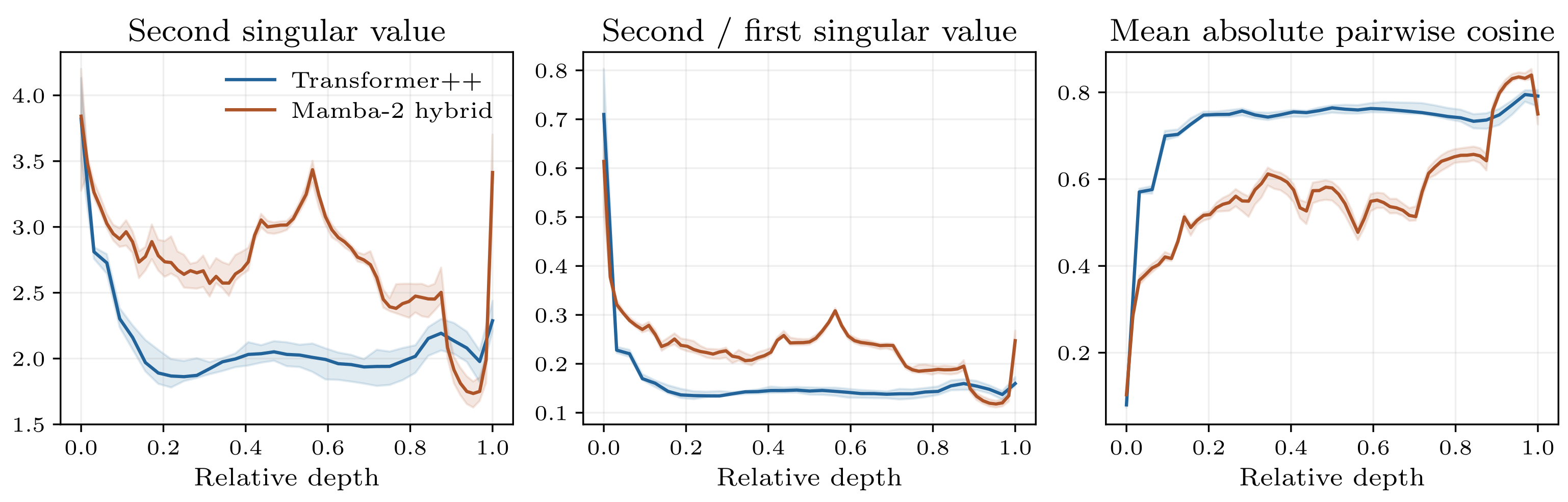}
 \caption{Token geometry in two pretrained models evaluated on the same 16 WikiText-2 passages. From left to right, the panels show the second singular value $\sigma_2(X_\ell)$, the ratio $\sigma_2(X_\ell)/\sigma_1(X_\ell)$, and the mean absolute pairwise cosine similarity. The horizontal axis gives the relative depth $\ell/L$, with zero denoting the embedding layer and one the final block. Lines show medians across passages, and shaded bands show the interquartile ranges.}
 \label{fig:pretrained-rank}
\end{figure}
\endgroup

\section{Conclusion}\label{sec:conclusion}

We have shown how mixing softmax attention with recurrent memory can prevent rank-one collapse in a model of deep self-attention. For the three memory rules studied here, neither softmax attention nor recurrent memory alone admits a stable noncollinear equilibrium. In the hybrid model, memory can balance the attraction induced by softmax attention. Under explicit conditions on memory anisotropy or state-dependent gating, this balance yields locally attracting families of rank-two equilibria that coexist with the stable aligned state. Along the constructed branch, the second singular value and the slowest transverse linear decay rate vanish linearly as the mixing coefficient approaches the antipodal threshold. The pretrained-model comparison is consistent with weaker rank collapse at finite depth in the hybrid model.

\appendix
\section{Proofs}\label{app:proofs}

\subsection{Alignment and Pure Memory}\label{app:baseline}

\begin{proof}[Proof of Proposition~\ref{prop:aligned}]
At $U$, we have $\mathcal P_{x_i}x_j=\mathcal P_u u=0$ for all $j<i$. When we differentiate \eqref{eq:expanded} in a tangent direction $\xi\perp u$ at $x_i=u$, the derivatives of the scalar weights multiply $\mathcal P_u u=0$. Only the derivatives of the projected vectors contribute to the diagonal Jacobian blocks. Using $\mathcal P_xu=u-(x^\top u)x$ and $\xi^\top u=0$, we obtain
\[
 \left.D_x(\mathcal P_xu)\right|_{x=u}[\xi]
 =-(\xi^\top u)u-(u^\top u)\xi
 =-\xi.
\]
The weights at alignment are $\ell_{ij}(U)=b(u)u^\top \mathsf A(u)^{i-j}u$ and $a_{ij}(U)=1/i$. Hence
\begin{equation}\label{eq:aligned-jacobian}
 J_{ii}=-\left[\alpha b(u)\sum_{m=1}^{i-1}u^\top \mathsf A(u)^m u
 +(1-\alpha)\frac{i-1}{i}\right]I_{d-1},\quad 2\le i\le n.
\end{equation}
Since $b(u)>0$ and every power $\mathsf A(u)^m$ is positive definite, each diagonal block $J_{ii}$ is negative definite for every $\alpha\in[0,1]$, including the endpoints. As $J$ is block lower triangular, all its eigenvalues lie in the open left half-plane, and hence $J$ is Hurwitz.

In a chart centered at $U$, the derivative of the time-$T$ map at $U$ is $e^{TJ(U,\alpha)}$ \cite{teschl2012}. For each $\alpha_0\in[0,1]$, choose $T>0$ so that $\|e^{TJ(U,\alpha_0)}\|<1/2$. By smooth dependence, the time-$T$ map has Lipschitz constant at most $3/4$ on a common ball for $\alpha$ near $\alpha_0$, and the flow maps for $0\le t\le T$ are uniformly Lipschitz there. Since $U$ is fixed, iteration gives \eqref{eq:aligned-decay} with common constants on this parameter neighborhood. A finite cover of $[0,1]$ gives the uniform estimate.
\end{proof}

\begin{proof}[Proof of Proposition~\ref{prop:pure-memory}]
For $\alpha=1$, let $k$ be the first noncollinear position and write $x=x_k$. Its predecessors may be either $u$ or $-u$. Under constant matrix memory, their outer products give
\[
 M_{k-1}=\left(\sum_{m=0}^{k-2}A^m u\right)u^\top.
\]
Writing $w=AM_{k-1}u$, the $k$th field is $(x^\top w)\mathcal P_xu$. A noncollinear equilibrium requires $x^\top w=0$, while $\mathcal P_xu\ne0$. At this equilibrium, $J_{kk}\xi=(w^\top\xi)\mathcal P_xu$, so
\[
 J_{kk}\mathcal P_xu=(u^\top w)\mathcal P_xu,
 \qquad u^\top w=\sum_{m=1}^{k-1}u^\top A^m u>0.
\]
Thus $J_{kk}$ has a positive eigenvalue.

For state-dependent scalar forgetting and the gated delta rule, write $M_j=m_j uu^\top$ for $0\le j<k$. Since $x_j\in\{u,-u\}$, the scalar amplitudes satisfy
\[
 m_0=0,\qquad
 m_j=\gamma(x_j)m_{j-1}+b(x_j)>0,\quad 1\le j<k.
\]
For both memory rules,
\[
 x^\top\mathsf A(x)=\gamma(x)x^\top,
\]
where $\gamma(x)$ is the scalar forgetting factor or $\rho(1-\delta(x))$ for the gated delta rule, respectively. For the present collinear prefix, the memory coefficient is
\[
 \ell(x)=m_{k-1}x^\top\mathsf A(x)u
 =m_{k-1}\gamma(x)u^\top x.
\]
Since $m_{k-1}\gamma(x)>0$, a noncollinear equilibrium requires $x\perp u$. Differentiation gives
\begin{equation}\label{eq:gate-derivative}
 \begin{aligned}
 \nabla_S\ell(x)^\top\mathcal P_xu
 &=m_{k-1}\bigl[\gamma(x)\|\mathcal P_xu\|^2
 +(u^\top x)\nabla_S\gamma(x)^\top\mathcal P_xu\bigr],\\
 \left.\nabla_S\ell(x)^\top\mathcal P_xu\right|_{x\perp u}
 &=m_{k-1}\gamma(x)>0.
 \end{aligned}
\end{equation}
At $x\perp u$, we have $\mathcal P_xu=u$, so differentiating $\ell(x)\mathcal P_xu$ yields $J_{kk}u=m_{k-1}\gamma(x)u$. In each of the three cases the block has a positive eigenvalue. The characteristic polynomial of the full triangular Jacobian is the product of those of its diagonal blocks, so this eigenvalue is also present in the full system. The equilibrium is consequently unstable on $\Mu$.
\end{proof}

\subsection{Construction of the Noncollinear Branch}\label{app:construction}

\begin{proof}[Proof of Lemma~\ref{lem:reduction}]
Starting from $M_0=0$, the recurrence with $x_j=u$ gives
\[
 M_j=\mathsf A(u)M_{j-1}+b(u)uu^\top,\qquad j<k.
\]
Iteration yields \eqref{eq:prefix-memory}. Both attention outputs at these positions are parallel to $u$, so their projected vector fields vanish. By uniqueness of solutions, $x_j(0)=u$ for all $j<k$ implies that $x_j(t)=u$ for all $j<k$ and $t\ge0$. At the next position, writing $x=x_k$ and using $M_{k-1}=(M_{k-1}u)u^\top$, we obtain
\[
 M_k^\top x=\ell(x)u+b(x)x,\qquad
 \mathcal A_k^{\mathrm F}=a(x)u+(1-a(x))x.
\]
Projection removes the terms parallel to $x$ and gives \eqref{eq:reduced}.
\end{proof}

To construct noncollinear zeros of $f$ near $(-u,\alpha_c)$, we further require $\nabla_S\ell(-u)\ne0$. Since the spherical gradient of $x\mapsto u^\top x$ vanishes at $x=-u$, we have
\[
 \nabla_S f(-u,\alpha_c)
 =\alpha_c\nabla_S\ell(-u)\ne0,
\]
which allows us to apply the implicit function theorem to the scalar balance equation.

The softmax term in \eqref{eq:transverse-eigenvalue} follows from $\nabla_S a(x)=\beta a(x)(1-a(x))\mathcal P_xu$. Along the reduced flow, $\frac{d}{dt}f(x,\alpha)=\lambda(x,\alpha)f(x,\alpha)$. Thus a negative value of $\lambda$ implies that small deviations from the balance condition $f=0$ decay locally.

\begin{proof}[Proof of Lemma~\ref{lem:scalar-branch}]\leavevmode\newline
Choose the unit tangent direction $v=-\nabla_S\ell(-u)/\|\nabla_S\ell(-u)\|$ and set $x(\theta)=-\cos\theta\,u+\sin\theta\,v$. Since $v\perp u$ and $f(-u,\alpha_c)=0$, the two relevant derivatives at $(\theta,\alpha)=(0,\alpha_c)$ satisfy
\begin{equation}\label{eq:branch-derivatives}
 \begin{aligned}
 \left.\partial_\theta f(x(\theta),\alpha_c)\right|_{\theta=0}
 &=-\alpha_c\|\nabla_S\ell(-u)\|<0,\\
 \left.\partial_\alpha f(-u,\alpha)\right|_{\alpha=\alpha_c}
 &=\ell(-u)-a(-u)<0.
 \end{aligned}
\end{equation}
The first derivative is nonzero, so the implicit function theorem solves $f(x(\theta),\alpha)=0$ for a unique $C^2$ function $\theta=\theta(\alpha)$ near $(0,\alpha_c)$. Differentiating this identity and using \eqref{eq:branch-derivatives} gives
\begin{equation*}
 \theta'(\alpha_c)
 =-\frac{\partial_\alpha f(-u,\alpha_c)}
 {\partial_\theta f(x(0),\alpha_c)}
 =-\frac{a(-u)-\ell(-u)}
 {\alpha_c\|\nabla_S\ell(-u)\|}<0.
\end{equation*}
Since $\theta(\alpha_c)=0$ and $\theta'(\alpha_c)<0$, we have $\theta(\alpha)>0$ for $\alpha<\alpha_c$ sufficiently close to $\alpha_c$. Set $\overline{x}_k(\alpha):=x(\theta(\alpha))$. By construction, this is a $C^2$ curve satisfying $f(\overline{x}_k(\alpha),\alpha)=0$. Moreover, $\overline{x}_k(\alpha)$ is noncollinear with $u$ and converges to $-u$ as $\alpha\uparrow\alpha_c$.

It remains to verify the sign of the transverse eigenvalue. Along the chosen curve, we have $\mathcal P_{x(\theta)}u=\sin\theta\,x'(\theta)$. By continuity, $\partial_\theta f(x(\theta),\alpha)$ remains negative near $(0,\alpha_c)$, where the derivative is taken with $\alpha$ fixed. Since $\sin\theta(\alpha)>0$, it follows that
\[
\lambda(\overline{x}_k(\alpha),\alpha)
=
\sin\theta(\alpha)\,
\left.
\partial_\theta f(x(\theta),\alpha)
\right|_{\theta=\theta(\alpha)}
<0.
\]
\end{proof}

While this scalar balance determines the equilibrium condition at position $k$, the equilibrium equations for the subsequent tokens must also be solved to obtain a configuration of the full system. We therefore examine the corresponding diagonal Jacobian blocks at $U_k$.

Write $U_k=(u_1,\ldots,u_n)$, where $u_k=-u$ and $u_j=u$ for $j\ne k$. Since $u_ju_j^\top=uu^\top$, the memory recurrence at $U_k$ becomes
\[
 M_0=0,\qquad M_j=\mathsf A(u_j)M_{j-1}+b(u_j)uu^\top.
\]
In particular, $M_j=(M_ju)u^\top$. For each $i>k$, hold the preceding tokens at their values in $U_k$ and write $x$ for the current token. The projected memory contribution is
\[
 \mathcal P_x M_i^\top x
 =\bigl(x^\top\mathsf A(x)M_{i-1}u\bigr)\mathcal P_xu.
\]
The preceding tokens consist of $i-2$ copies of $u$ and one copy of $-u$. Hence, at $x=u$, the coefficient of $\mathcal P_xu$ in the projected softmax contribution is
\[
 \frac{(i-2)e^\beta-e^{-\beta}}
 {(i-1)e^\beta+e^{-\beta}}.
\]
As in the proof of Proposition~\ref{prop:aligned}, the terms involving derivatives of these scalar coefficients vanish at $x=u$ because $\mathcal P_uu=0$, while the tangential derivative of $x\mapsto\mathcal P_xu$ is $-I_{d-1}$. Consequently, the diagonal Jacobian block is
\begin{equation}\label{eq:antipodal-blocks}
 \begin{aligned}
 J_{ii}(U_k,\alpha)
 ={}&-\alpha
 \bigl(u^\top\mathsf A(u)M_{i-1}u\bigr)I_{d-1}-(1-\alpha)
 \frac{(i-2)e^{2\beta}-1}{(i-1)e^{2\beta}+1}I_{d-1}.
 \end{aligned}
\end{equation}
If $J_{ii}(U_k,\alpha_c)$ is Hurwitz for every $i>k$, the Jacobian of the remaining equilibrium equations is block lower triangular with invertible diagonal blocks. The implicit function theorem then determines the subsequent equilibrium positions. The Hurwitz property also ensures that these diagonal blocks retain their stability near $(U_k,\alpha_c)$.

\begin{proof}[Proof of Lemma~\ref{lem:remaining-tokens}]
When $k=n$, there are no remaining equilibrium equations. For $k<n$, fix $x_j=u$ for $j<k$ and consider
\[
 F_{k+1}(X,\alpha)=\cdots=F_n(X,\alpha)=0,
\]
with $x_k$ and $\alpha$ as parameters. At $(-u,\alpha_c)$, the suffix $(u,\ldots,u)$ solves these equations because $U_k$ is an equilibrium. In local coordinates centered at this suffix, the Jacobian with respect to the suffix variables is block lower triangular, with diagonal blocks $J_{ii}(U_k,\alpha_c)$ for $i>k$. Its determinant is
\[
 \prod_{i=k+1}^n\det J_{ii}(U_k,\alpha_c)\ne0.
\]
The implicit function theorem therefore gives a unique $C^2$ solution $(x_{k+1},\ldots,x_n)=\Psi(x_k,\alpha)$ near $(-u,\alpha_c)$, with $\Psi(-u,\alpha_c)=(u,\ldots,u)$.
\end{proof}

\begin{proof}[Proof of Theorem~\ref{thm:noncollinear-branch}]
Lemma~\ref{lem:scalar-branch} gives a $C^2$ branch $\overline{x}_k(\alpha)$ converging to $-u$ as $\alpha\uparrow\alpha_c$. Lemma~\ref{lem:remaining-tokens} determines the equilibrium positions of the remaining tokens through $\Psi$, with $\Psi(-u,\alpha_c)=(u,\ldots,u)$. Combining these two constructions gives the full equilibrium
\[
\overline{X}(\alpha)
=
\bigl(u,\ldots,u,\overline{x}_k(\alpha),
\Psi(\overline{x}_k(\alpha),\alpha)\bigr).
\]
This branch is $C^2$ and converges to $U_k$ as $\alpha\uparrow\alpha_c$.

Fix $\alpha<\alpha_c$ sufficiently close to $\alpha_c$. By \eqref{eq:branch-sign}, $\lambda(\overline{x}_k(\alpha),\alpha)<0$, which implies that $\nabla_S f(\overline{x}_k(\alpha),\alpha)\neq0$. Thus the zero set of $f(\cdot,\alpha)$ is regular near $\overline{x}_k(\alpha)$. With $x_1=u$ fixed, the first $k-1$ equations form a closed system whose Jacobian is invertible at alignment by \eqref{eq:aligned-jacobian} and block triangularity. Hence the first $k-1$ tokens of every nearby equilibrium are all equal to $u$. Once $x_k$ is specified, Lemma~\ref{lem:remaining-tokens} uniquely determines the remaining equilibrium positions. Consequently, the nearby equilibria form the set
\begin{equation}\label{eq:equilibrium-graph}
\mathcal E_\alpha
=
\bigl\{
(u,\ldots,u,x_k,\Psi(x_k,\alpha)):
f(x_k,\alpha)=0
\bigr\},
\end{equation}
where $x_k$ ranges over a sufficiently small neighborhood of $\overline{x}_k(\alpha)$ in $\Sph^{d-1}$. The regular scalar equation $f(x_k,\alpha)=0$ defines a $(d-2)$-dimensional $C^2$ manifold on the sphere. Since $\Psi$ is $C^2$, its graph $\mathcal E_\alpha$ has the same dimension and regularity. The branch $\overline{X}(\alpha)$ selects one member of this manifold at each parameter.

It remains to verify that these equilibria have rank two. For every $i>k$, the coefficient of $u$ in $W_i(U_k,\alpha_c)$ is the sum of the memory and softmax coefficients multiplying $-I_{d-1}$ in \eqref{eq:antipodal-blocks}. This sum is positive by the assumed Hurwitz property of $J_{ii}(U_k,\alpha_c)$, so $W_i(U_k,\alpha_c)\neq0$. By continuity, these vectors remain nonzero along the branch for $\alpha$ sufficiently close to $\alpha_c$ and on each sufficiently small neighboring equilibrium manifold. Shrinking the neighborhood of $\overline{x}_k(\alpha)$ also ensures that $x_k\neq\pm u$ throughout. Lemma~\ref{lem:rank-two} therefore gives rank two for every configuration in $\mathcal E_\alpha$, including $\overline{X}(\alpha)$.
\end{proof}

\subsection{The Three Memory Rules}\label{app:rules}

\begin{proof}[Proof of Proposition~\ref{prop:memory-rules}]
We compute $\ell(-u)$ and $\nabla_S\ell(-u)$ and check the sign of the later memory coefficients in \eqref{eq:antipodal-blocks}.
\begin{enumerate}[label=\arabic*.,font=\normalfont,itemsep=4pt,topsep=3pt]
\item \textit{Constant matrix memory.} We have $AM_{k-1}u=\sum_{j=1}^{k-1}A^ju$, and hence
\[
 \ell(x)=x^\top AM_{k-1}u,\qquad \ell(-u)<0,\qquad
 \nabla_S\ell(-u)=\mathcal P_u AM_{k-1}u.
\]
The strict inequality follows from positive definiteness of each power of $A$. The polynomial $\sum_{j=1}^{k-1}\lambda^j$ is strictly increasing on $(0,1)$, so $\sum_{j=1}^{k-1}A^j$ and $A$ have the same eigenspaces. Therefore $\mathcal P_u AM_{k-1}u\ne0$ precisely when $Au\notin\operatorname{span}\{u\}$. At $U_k$, all outer products are $uu^\top$, so $M_j=\sum_{m=0}^{j-1}A^m uu^\top$ and $u^\top AM_{i-1}u>0$ for every $i>k$.

\item \textit{State-dependent scalar forgetting.} For the aligned prefix, $M_{k-1}=m_{k-1}uu^\top$, where $m_{k-1}=\sum_{j=0}^{k-2}\gamma(u)^j>0$. Thus
\[
 \begin{aligned}
 \ell(x)&=m_{k-1}\gamma(x)u^\top x,\qquad \ell(-u)<0,\\
 \nabla_S\ell(-u)&=-m_{k-1}\nabla_S\gamma(-u).
 \end{aligned}
\]
At $U_k$, write $M_j=m_j uu^\top$. The scalar amplitudes satisfy $m_0=0$ and $m_j=\gamma(u_j)m_{j-1}+1>0$ for $j\ge1$. Thus the later memory coefficients in \eqref{eq:antipodal-blocks} are positive.

\item \textit{Gated delta rule.} Write $\gamma(x)=\rho(1-\delta(x))$ for the transition eigenvalue in the direction $x$. Symmetry gives $x^\top\mathsf A(x)=\gamma(x)x^\top$. For the aligned prefix, $M_{k-1}=m_{k-1}uu^\top$, where
\[
 \begin{aligned}
 m_{k-1}&=\delta(u)\sum_{j=0}^{k-2}\gamma(u)^j>0,\\
 \ell(x)&=m_{k-1}\gamma(x)u^\top x,\qquad \ell(-u)<0,\\
 \nabla_S\ell(-u)&=\rho m_{k-1}\nabla_S\delta(-u).
 \end{aligned}
\]
At $U_k$, the amplitudes in $M_j=m_j uu^\top$ satisfy $m_0=0$ and $m_j=\gamma(u_j)m_{j-1}+\delta(u_j)>0$ for $j\ge1$, so the later memory coefficients are positive.
\end{enumerate}
In each case Theorem~\ref{thm:noncollinear-branch} gives the rank-two equilibrium manifold, and Corollary~\ref{cor:branch-attraction} gives local attraction.
\end{proof}

\subsection{Local Attraction}\label{app:attraction}

\begin{proof}[Proof of Lemma~\ref{lem:local-manifold}]
Since $\overline{X}$ is an equilibrium with $\overline{x}_k\neq\pm u$, the scalar reduction gives $f(\overline{x}_k,\alpha_0)=0$. Moreover, Assumption~\ref{ass:local-attraction} implies
\[
\nabla_S f(\overline{x}_k,\alpha_0)^\top
\mathcal P_{\overline{x}_k}u
=
\lambda(\overline{x}_k,\alpha_0)<0.
\]
Thus $\nabla_S f(\overline{x}_k,\alpha_0)\neq0$. The implicit function theorem, with $\alpha$ treated as a parameter, shows that the solutions of $f(x_k,\alpha)=0$ near $\overline{x}_k$ admit local parametrizations by $d-2$ free coordinates, with $C^2$ dependence on both these coordinates and $\alpha$.

With $x_1=u$ fixed, the first $k-1$ equilibrium equations form a closed system. Its Jacobian at alignment is block lower triangular with invertible diagonal blocks by \eqref{eq:aligned-jacobian}, so the aligned configuration is locally unique. Hence these tokens remain equal to $u$ at every nearby equilibrium. Since $F_i$ depends only on $x_1,\ldots,x_i$, the Jacobian of the remaining equilibrium equations with respect to $(x_{k+1},\ldots,x_n)$ is block lower triangular. At $(\overline{X},\alpha_0)$, its diagonal blocks are $J_{ii}(\overline{X},\alpha_0)$, which are invertible by Assumption~\ref{ass:local-attraction}. Applying the same implicit-function argument as in Lemma~\ref{lem:remaining-tokens}, now at $(\overline{X},\alpha_0)$, therefore gives a unique local $C^2$ map $\Psi(x_k,\alpha)$ satisfying $\Psi(\overline{x}_k,\alpha_0) =(\overline{x}_{k+1},\ldots,\overline{x}_n)$. When $k=n$, there are no remaining positions to determine.

Every nearby equilibrium is consequently obtained by choosing $x_k$ near $\overline{x}_k$ with $f(x_k,\alpha)=0$ and setting
\[
X=(u,\ldots,u,x_k,\Psi(x_k,\alpha)),
\]
where the final tuple is omitted when $k=n$. Conversely, every configuration obtained this way satisfies all equilibrium equations. This gives the local graph representation \eqref{eq:equilibrium-graph}, now centered at $\overline{x}_k$. The graph has the same dimension, namely $d-2$. Its parametrizations are $C^2$ jointly in the free coordinates and $\alpha$, which proves the claimed regularity and parameter dependence.
\end{proof}

\begin{proof}[Proof of Proposition~\ref{prop:transverse-spectrum}]
Fix a nearby equilibrium $X\in\mathcal E_\alpha$, with $x_1=u$ held fixed. We first examine the block $J_{kk}$. Since $x_k\ne\pm u$, the tangent vector $\mathcal P_{x_k}u$ is nonzero. At equilibrium, $f(x_k,\alpha)=0$, so
\[
 J_{kk}\xi=\bigl(\nabla_S f(x_k,\alpha)^\top\xi\bigr)\mathcal P_{x_k}u,
 \qquad \xi\in T_{x_k}\Sph^{d-1}.
\]
Taking $\xi=\mathcal P_{x_k}u$ gives
\[
 J_{kk}\mathcal P_{x_k}u
 =\lambda(x_k,\alpha)\mathcal P_{x_k}u.
\]
The eigenvalue is negative by Assumption~\ref{ass:local-attraction} and continuity. Every tangent vector $\xi\perp\nabla_S f(x_k,\alpha)$ belongs to $\ker J_{kk}$. Since $\nabla_S f(x_k,\alpha)^\top\mathcal P_{x_k}u=\lambda(x_k,\alpha)\ne0$, this kernel has dimension $d-2$ and does not contain $\mathcal P_{x_k}u$. A basis of the kernel together with $\mathcal P_{x_k}u$ therefore forms a basis of eigenvectors for $J_{kk}$. Hence the block has one negative eigenvalue and $d-2$ zero eigenvalues.

For the full Jacobian, the blocks for $2\le i<k$ are Hurwitz by \eqref{eq:aligned-jacobian}, and those for $i>k$ remain Hurwitz near the reference equilibrium by continuity. Since $J_{ij}=0$ for $j>i$, the eigenvalues of $J$, counted with algebraic multiplicity, are those of its diagonal blocks. Consequently, zero has algebraic multiplicity $d-2$, and all other eigenvalues have negative real parts.

Finally, the vector field vanishes at every point of $\mathcal E_\alpha$. Differentiating this identity along curves in the manifold shows that
\[
T_X\mathcal E_\alpha\subseteq\ker J.
\]
Since $\mathcal E_\alpha$ has dimension $d-2$, its tangent space already supplies $d-2$ independent zero eigenvectors. The dimension of $\ker J$ cannot exceed the algebraic multiplicity of zero, so $\ker J=T_X\mathcal E_\alpha$. For $d>2$, the geometric and algebraic multiplicities of zero are therefore equal, which means that zero is semisimple. For $d=2$, there are no zero eigenvalues and $J$ is Hurwitz.
\end{proof}

\begin{proof}[Proof of Lemma~\ref{lem:normal-decay}]
Since $F_y(z,0)=F_z(z,0)=0$, the integral identities
\[
 F_y(z,y)=\int_0^1D_yF_y(z,\tau y)y\,d\tau,\quad
 F_z(z,y)=\int_0^1D_yF_z(z,\tau y)y\,d\tau
\]
express both fields in terms of the transverse displacement. Continuity at $(0,0,\alpha_0)$ gives $[D_yF_y(z,y)]^\top P+PD_yF_y(z,y)\preceq-I/2$ on a common coordinate and parameter neighborhood. A uniform bound on $D_yF_z$ then yields
\begin{equation}\label{eq:drift-bounds}
 \frac{d}{dt}\|y\|_P^2\le-2\eta\|y\|_P^2,\quad
 \|\dot z\|\le L\|y\|_P,
\end{equation}
where $\eta=1/(4\lambda_{\max}(P))$. Integrating \eqref{eq:drift-bounds} gives \eqref{eq:normal-decay} while the solution stays in the chart, and
\[
 \|z(t)-z(0)\|\le L\int_0^t\|y(\tau)\|_P\,d\tau
 \le\frac{L}{\eta}\|y(0)\|_P.
\]
Choose a coordinate neighborhood $\|z\|<r_z$, $\|y\|_P<r_y$ within which the preceding estimates hold. If $\|z(0)\|<r_z/2$ and $\|y(0)\|_P<\min\{r_y/2,\eta r_z/(4L)\}$, then, as long as the trajectory remains in this neighborhood,
\[
 \begin{aligned}
 \|y(t)\|_P
 &\le \|y(0)\|_P<r_y/2,\\
 \|z(t)\|
 &\le \|z(0)\|+\frac{L}{\eta}\|y(0)\|_P
 <3r_z/4.
 \end{aligned}
\]
Since neither boundary can be reached, the trajectory remains in the coordinate neighborhood for all $t\ge0$, and hence \eqref{eq:normal-decay} holds for all $t\ge0$. The neighborhood and constants can be chosen uniformly for $\alpha$ near $\alpha_0$.
\end{proof}

\begin{proof}[Proof of Theorem~\ref{thm:local-convergence}]
Lemma~\ref{lem:local-manifold} gives the equilibrium manifolds. It remains to identify the limit of each nearby trajectory and estimate its convergence rate. For $t'>t$, Lemma~\ref{lem:normal-decay} gives
\[
 \|z(t')-z(t)\|
 \le\int_t^{t'}\|\dot z(\tau)\|\,d\tau
 \le\frac{L}{\eta}e^{-\eta t}\|y(0)\|_P.
\]
Thus $z(t)$ is Cauchy, with a limit $z_\infty$ satisfying the same tail bound. Together with $y(t)\to0$, this identifies the limit $X_\infty$ as the equilibrium represented by $(z_\infty,0)$.

On a smaller common chart, the coordinate map and its inverse are uniformly Lipschitz. Here $\mathcal E_\alpha$ is restricted to this chart, and the initial neighborhood is chosen small enough that the trajectory and its limit remain in it. Since every $Y\in\mathcal E_\alpha$ in this chart has transverse coordinate zero, $\|y(0)\|_P\le C\|X(0)-Y\|_\infty$. Taking the infimum over $Y$ and using the inverse chart gives
\[
 \begin{aligned}
 \|y(0)\|_P&\le C\operatorname{dist}_\infty(X(0),\mathcal E_\alpha),\\
 \|X(t)-X_\infty\|_\infty
 &\le C\bigl(\|y(t)\|_P+\|z(t)-z_\infty\|\bigr).
 \end{aligned}
\]
The tail bound and \eqref{eq:normal-decay} now give \eqref{eq:noncollinear-convergence}, with constants uniform near $\alpha_0$. For $d=2$, there is no $z$ coordinate, and normal decay alone proves convergence to the isolated equilibrium.
\end{proof}

\subsection{Stability and Scaling at the Antipodal Threshold}\label{app:threshold}

\begin{proof}[Proof of Proposition~\ref{prop:antipodal-stability}]
At $x=-u$, we have $D(\mathcal P_xu)[\xi]=\xi$ for every $\xi\in T_{-u}\mathbb S^{d-1}$. Hence
\[
J_{kk}(U_k,\alpha)
= f(-u,\alpha)I_{d-1}
= [a(-u)-\ell(-u)](\alpha_c-\alpha)I_{d-1}.
\]
The diagonal blocks for $2\le i<k$ are Hurwitz by \eqref{eq:aligned-jacobian}. Since the full Jacobian is block lower triangular, the positive eigenvalues of $J_{kk}$ imply instability for $\alpha<\alpha_c$, whereas all diagonal blocks are Hurwitz for $\alpha>\alpha_c$ under the stated condition.

Under the assumptions of Theorem~\ref{thm:noncollinear-branch}, the diagonal blocks with $i>k$ are Hurwitz at $\alpha_c$. By continuity, they remain Hurwitz for $\alpha>\alpha_c$ sufficiently close to $\alpha_c$, which proves the last assertion.
\end{proof}

\begin{proof}[Proof of Proposition~\ref{prop:critical-scaling}]
By Lemma~\ref{lem:scalar-branch}, we have $\theta(\alpha_c)=0$ and $\theta'(\alpha_c)=-c_\alpha/c_x$. Hence Taylor expansion gives
\[
 \theta(\alpha)=\frac{c_\alpha}{c_x}(\alpha_c-\alpha)
 +O((\alpha_c-\alpha)^2).
\]
The same lemma gives $\lambda=\sin\theta\,\partial_\theta f(x(\theta),\alpha)$. Using \eqref{eq:branch-derivatives} and the $C^2$ regularity of $f$, we obtain
\[
 \begin{aligned}
 \lambda
 &=\bigl(\theta+O(\theta^3)\bigr)
   \bigl(-c_x+O(\alpha_c-\alpha)\bigr)\\
 &=-c_\alpha(\alpha_c-\alpha)+O((\alpha_c-\alpha)^2).
 \end{aligned}
\]
To estimate the second singular value, use \eqref{eq:singular-value-bound} to obtain
\[
 \sigma_2(\overline{X}(\alpha))
 \ge\sqrt{1-\cos\theta}=\sqrt{2}\sin(\theta/2).
\]
Since $\theta=\Theta(\alpha_c-\alpha)$, this gives a lower bound of order $\alpha_c-\alpha$. The $C^2$ branch construction in Theorem~\ref{thm:noncollinear-branch} also gives $\|\overline{X}(\alpha)-U_k\|_2=O(\alpha_c-\alpha)$. Since $U_k$ has rank one, the singular-value perturbation inequality yields
\[
 \sigma_2(\overline{X}(\alpha))
 \le\|\overline{X}(\alpha)-U_k\|_2=O(\alpha_c-\alpha).
\]
These bounds give $\sigma_2(\overline{X}(\alpha))=\Theta(\alpha_c-\alpha)$.

If $k=n$, then $\overline{X}^\top\overline{X} =(n-1)uu^\top+\overline{x}_k\overline{x}_k^\top$. Its restriction to the plane spanned by $u$ and the unit direction $v$ from Lemma~\ref{lem:scalar-branch} has trace $n$ and determinant $(n-1)\sin^2\theta$. Consequently,
\[
 \sigma_1^2+\sigma_2^2=n,\qquad
 \sigma_1^2\sigma_2^2=(n-1)\sin^2\theta.
\]
Since $\sigma_2=O(\theta)$ by the preceding estimates, $\sigma_1^2=n+O(\theta^2)$, and hence
\[
 \sigma_2^2
 =\frac{(n-1)\sin^2\theta}{n+O(\theta^2)}
 =\frac{n-1}{n}\theta^2+O(\theta^4).
\]
Taking the square root and substituting the expansion of $\theta$ proves \eqref{eq:last-token-expansion}.
\end{proof}

\begingroup
\small
\bibliographystyle{siam}
\bibliography{references}
\endgroup

\end{document}